\documentclass[letterpaper]{article}
\usepackage[preprint]{aaai2027}
\usepackage[hyphens]{url}
\usepackage{graphicx}
\usepackage{amsmath,amssymb}
\usepackage{natbib}
\usepackage{caption}
\usepackage{booktabs}
\usepackage{bibunits}
\defaultbibliographystyle{aaai2027}
\title{{\normalfont\small\itshape Accepted for archival publication at the AAAI 2027 Workshop on NeuroAI.}\\Unlocking Global Latent Workspaces at Scale \\for Naturalistic Multimodal Datasets}
\author{Roland Bertin-Johannet, Rufin VanRullen}
\affiliations{%
CerCo, CNRS UMR 5549, Universit\'e de Toulouse, Toulouse, France\\
ANITI, Artificial and Natural Intelligence Toulouse Institute, Toulouse, France\\
ORCID: \texttt{0009-0007-4883-2999} (R.B.-J.), \texttt{0000-0002-3611-7716} (R.V.)\\
Correspondence: \texttt{roland.bertin-johannet@proton.me}}
\begin{document}
\renewcommand{\bibliography}[1]{\FloatBarrier\putbib[#1]}
\begin{bibunit}
\maketitle
\begin{abstract}
Global Latent Workspace (GLW) architectures are multimodal systems that connect pretrained specialist representations through a shared latent space. Previous work has demonstrated extensive robustness to input corruption and transfer of learned capabilities, but their performance on large-scale naturalistic multimodal datasets remains insufficiently characterized. Here, we evaluate GLW at ImageNet-scale, with five heterogeneous frozen specialists across vision, language and symbolic modalities. Our benchmark covers ImageNet classification, spatially controlled class-conditioned image generation, text-to-image generation, and image captioning. To assess whether jointly learning multiple translation directions compromises performance, we compare the GLW with dedicated unidirectional baselines. GLW outperforms selected baselines in spatial control and text-to-image generation, and remains competitive with an architecture-matched ImageNet classifier and a dedicated captioning baseline. We then compare GLW with other recent shared-latent approaches, finding that GLW achieves the best results in image classification, text-to-image generation, and spatially controlled image generation, while remaining competitive in image captioning. A similar qualitative outcome is obtained on an independently established image-text-audio benchmark. Thus, we show that GLW can connect several frozen specialists across multiple modalities, and provide competitive multimodal representations on ImageNet-scale naturalistic datasets.
\end{abstract}

\begin{figure*}[t]
\centering
\includegraphics[width=.8\textwidth]{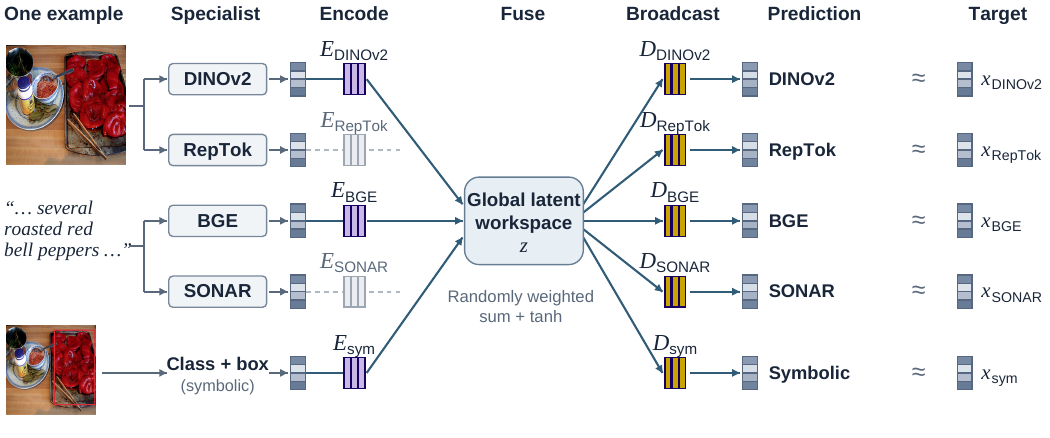}
\caption{\textbf{Training a Global Latent Workspace} to predict five specialist representations from a subset of views. Frozen backbones produce image and text feature vectors; the symbolic input is already a vector. In the example shown, the learned encoders $E_s$ (lavender) map the DINOv2, BGE, and symbolic vectors into a common space; during training we iterate over all possible specialist subsets for each batch. The active encoder outputs are averaged with randomly sampled weights and passed through $\tanh$ to form a single 1,024-dimensional state $z$. All five learned decoders $D_s$ (gold) read that same state. Each prediction is compared with its corresponding target: predicting an unobserved view trains translation, while predicting one of the input views trains reconstruction (the demi-cycle). We also use a pairwise contrastive loss between pre-fusion latents, and a full-cycle loss to recover an input after two consecutive translations, returning to the input modality.}
\label{fig:glw-architecture}
\end{figure*}

\section{Introduction}
\label{intro}

Multimodal deep learning systems can generate images from text, captions from images, audio from text, and so on. Many are trained for one task, one translation direction or a subset of the possible directions. Shared-latent architectures instead connect different representations through a common latent space, allowing multiple translations within one system. The Global Latent Workspace (GLW) is one such architecture \citep{vanrullen2021deep, devillers2025global}.

GLW draws its inspiration from Global Workspace Theory (GWT), which posits that conscious access in the brain involves specialized brain systems' information being selected, translated to a shared, \textit{amodal} representation, and broadcast back towards specialists \citep{baars1988cognitive,dehaene2001workspace}. Here, we investigate a computational architecture inspired by this principle (without addressing consciousness itself). \citet{vanrullen2021deep} proposed a deep-learning architecture in which independently trained neural specialists communicate through a shared latent workspace. This is a promising avenue of work: previous implementations have demonstrated multimodal learning with limited paired supervision \citep{devillers2025global}, cross-modal transfer of reinforcement-learning policies \citep{maytie2024zeroshot,maytie2025dreaming}, and improved robustness to corrupted inputs and transfer of learned selection strategies \citep{bertinjohannet2026attention}.

However, GLW has not been extensively evaluated on large-scale naturalistic datasets involving several heterogeneous specialists, potentially including specialists serving different functions within the same modality. Its performance relative to other recent shared-latent approaches also remains insufficiently characterized. Moreover, learning several translation directions within the same system may compromise performance compared with training a separate model for each direction, and it is currently uncertain whether shared-latent architectures suffer from this issue. We therefore ask:

\begin{itemize}
\item \textbf{Q1: Can a GLW architecture be successfully trained on ImageNet-scale naturalistic datasets?}
\item \textbf{Q2: Does jointly learning multiple translation directions compromise performance compared with models trained specifically for individual translations?}
\item \textbf{Q3: Does GLW perform competitively with other recent shared-latent architectures?}
\end{itemize}

\begin{figure*}[t]
\centering
\includegraphics[width=.65\textwidth]{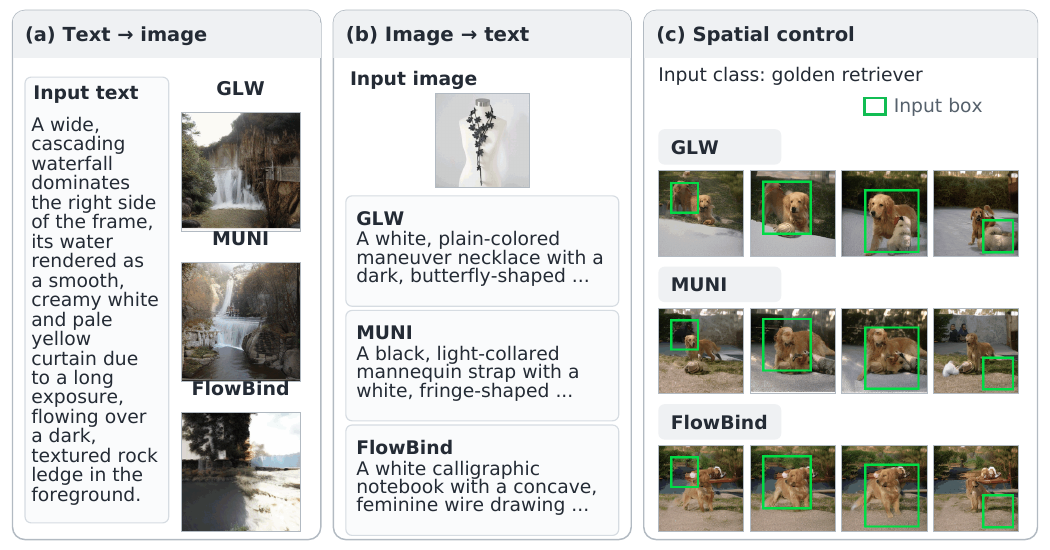}
\caption{Qualitative comparison on the augmented ImageNet benchmark (randomly chosen samples). Matched inputs are supplied to GLW, MUNI (endpoint), and FlowBind (ILR). (a) Text-to-image generation. (b) Image captioning. (c) Spatial control for class-conditioned image generation: we vary the input bounding box to qualitatively assess how closely each model follows its position and extent. Green outlines indicate the input boxes (targets). Quantitative results are reported in Table~\ref{tab:imagenet-shared}.}
\label{fig:imagenet-qual}
\end{figure*}

We first examine GLW with five heterogeneous specialists (Figure~\ref{fig:glw-architecture}) on an ImageNet-scale multimodal benchmark \citep{deng2009imagenet,russakovsky2015imagenet}. We evaluate image classification, spatially controlled image generation, text-to-image generation, and image captioning. Compared with dedicated unidirectional baselines, GLW matches an architecture-matched classifier, performs comparably to a dedicated image-captioning baseline, and outperforms selected baselines in spatial control and text-to-image generation (although a DINOv2 linear probe and larger image-generation models perform better on some measures). Among the shared-latent approaches, GLW achieves the best results in image classification, text-to-image generation, and spatially controlled image generation, while remaining competitive in image captioning.
Similarly, we evaluate GLW on the independently established image-text-audio benchmark introduced by FlowBind~\citep{cha2026flowbind}. GLW remains competitive with recent shared-latent alternatives on several one-to-one translation directions, although the relative advantages vary across tasks.

\section{Related Work}
\label{related}

\subsection{Multimodal Representation Learning and Generation}

Multimodal representation learning has largely relied on contrastive objectives to bring corresponding inputs from different modalities or specialists into a shared embedding space. CLIP, ImageBind, and LanguageBind follow this approach \citep{radford2021clip,girdhar2023imagebind,zhu2024languagebind}. More recently, CoMM and InfMasking have investigated how to preserve information that is specific to individual modalities or emerges from their interactions \citep{dufumier2025comm,wen2025infmasking}. Unlike our approach, these methods primarily address representation learning, and do not, out-of-the-box, decode back to specialist representations.

Several approaches have also been proposed for any-to-any multimodal generation. Unified-IO 2 and 4M represent different modalities through tokens processed by a common Transformer, with 4M-21 extending this approach to a larger collection of modalities, including features extracted from pretrained models \citep{lu2024unifiedio2,mizrahi2023fourm,bachmann2024fourm21}. NExT-GPT instead connects pretrained modality-specific encoders and generators through a large language model \citep{wu2024nextgpt}. Other approaches use generative diffusion or flow models: CoDi combines modality-specific diffusion models through shared conditioning and cross-modal generation mechanisms \citep{tang2023codi}, while OmniFlow models multimodal generation through rectified flows \citep{li2025omniflow}.

These architectures demonstrate that a single system can perform many multimodal tasks, although they differ substantially in how they represent and generate each modality, often relying on multi-token sequences. 
However, independently pretrained and frozen specialists, whose single-vector representations are connected through a shared, central space, have recently shown impressive advantages in efficiency and data scarcity, alongside impressive any-to-any translation and other properties \citep{cha2026flowbind,yeo2026muni,devillers2025global}. Thus, we look to investigate this more specific setting.

\subsection{Shared-Latent Translation Architectures}

Several architectures learn mappings between frozen modality-specific vector representations and a central latent space. FlowBind uses modality-specific invertible flows, trained with a flow-matching objective, to encode and decode representations through an encoder-conditioned shared central space \citep{cha2026flowbind}. When several input modalities are available, their encoded representations are averaged in the shared space. MUNI instead learns stochastic encoders, flow-based decoders that progressively transform noise into target modality representations, and a shared generative prior \citep{yeo2026muni}. In its PoE configuration, the inferred modality distributions are combined through a product of experts. Unlike FlowBind and our approach, MUNI is thought out for unconditional co-generation. Its training objective encourages the shared latent to retain the information needed to predict missing modalities and to generate mutually consistent outputs. At the same time, it seeks to exclude modality-specific details that can instead be generated by the decoders.

The Global Latent Workspace (GLW) follows a different formulation. It learns deterministic mappings between the shared workspace and frozen, pretrained specialist representations, using translation, contrastive, and cycle-consistency objectives \citep{devillers2025global} inspired by GWT. Encoded representations are fused through a weighted average, using random weights during training and equal weights or learned task-dependent weights at inference~\citep{bertinjohannet2026attention}.

\begin{figure*}[t]
\centering
\IfFileExists{figures/image_text_audio_six_directions.pdf}{%
 \includegraphics[width=.9\textwidth]{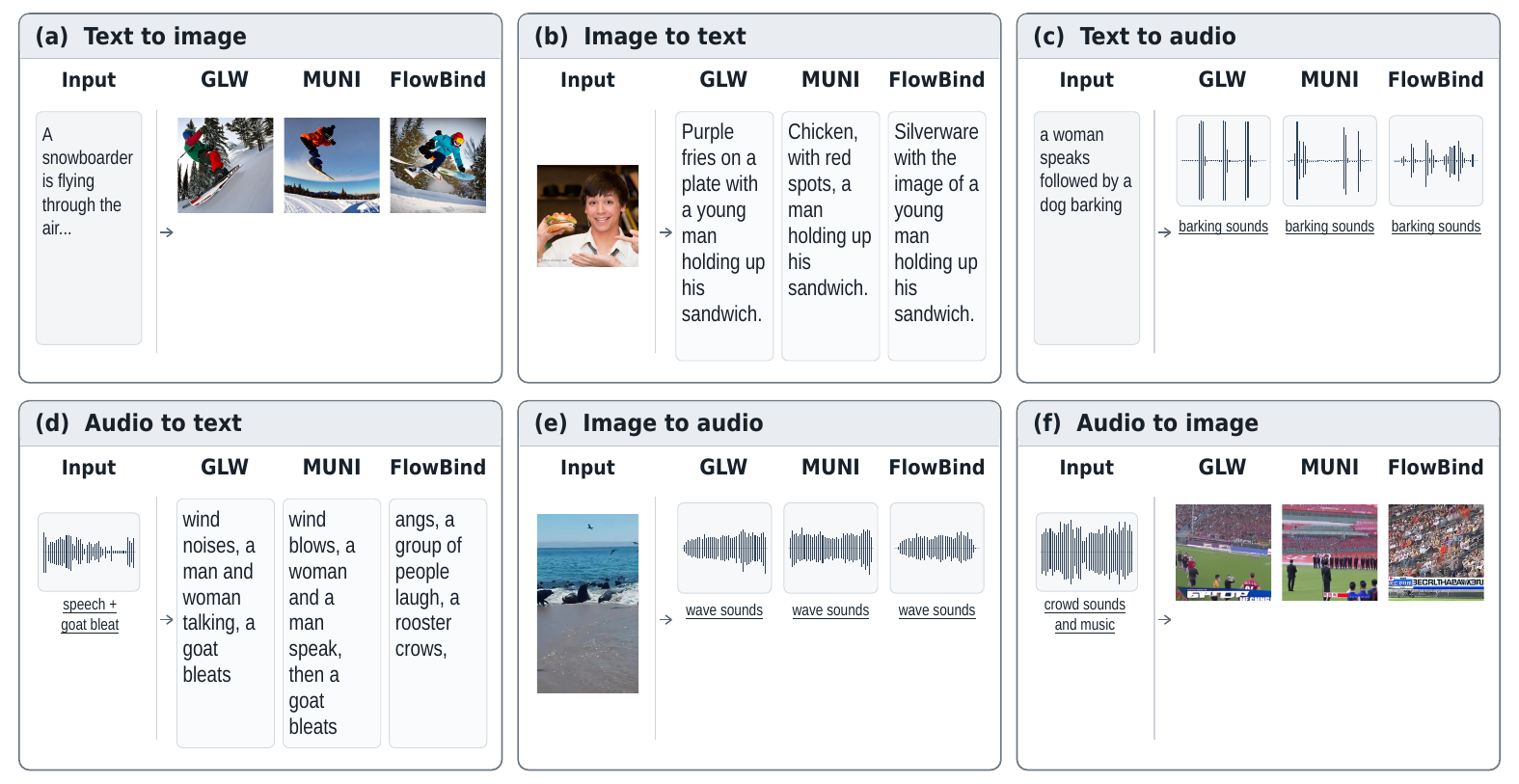}%
}{\fbox{\parbox[c][2.1in][c]{0.96\textwidth}{\centering Figure in preparation: one sample for each of six translation directions\\[5pt] \emph{2$\times$3 grid, each cell comparing GLW / MUNI / FlowBind}\\ Audio represented with waveforms and accompanying textual descriptions.}}}
\caption{Matched qualitative outputs for text$\leftrightarrow$image, text$\leftrightarrow$audio, and image$\leftrightarrow$audio. Labels under waveforms describe the audio content as the researchers heard it.}
\label{fig:external-qual}
\end{figure*}

\section{Five-Specialist ImageNet Experiment}
\label{sec:imagenet-experiment}

\subsection{Augmented ImageNet Dataset}
\label{sec:imagenet-dataset}

To evaluate GLW against recent shared-latent architectures and dedicated translators across several tasks, we construct a common ImageNet-derived benchmark. We augment ImageNet-2012 \citep{deng2009imagenet,russakovsky2015imagenet} with one generated caption and one detected object bounding-box per image. We use Qwen3-VL-30B-A3B-Instruct to produce captions with the ImageNet class as contextual information. We use YOLO11n to produce bounding boxes from the images, and select the highest-confidence bounding box to have one per image. The resulting \emph{symbolic} view concatenates the 1,000-class one-hot ImageNet label with four normalized box coordinates. The annotation prompts, detection failures, and evaluation exclusions are detailed in Supplementary Sec.~A.1.

The resulting dataset spans three modalities (image, language, symbolic). We choose five specialist representations. For images, DINOv2 provides semantic features \citep{oquab2024dinov2}, while RepTok provides image latents that can be rendered back into pixels \citep{gui2026reptok}. For text, BGE supplies sentence embeddings \citep{xiao2024cpack}, while SONAR supplies sentence representations with a pretrained text decoder \citep{duquenne2023sonar}. The symbolic class-and-box vector is already a ''specialist'' that requires no additional pretrained encoder. These five pretrained specialists remain frozen during all experiments reported here.

\subsection{Evaluation}
\label{sec:imagenet-eval}

We evaluate four source-to-target translation pathways on the official 50,000-image ImageNet validation set. For DINOv2$\to$symbolic class prediction, we measure top-1 accuracy.
For BGE$\to$RepTok text-to-image generation, we use the common FID, text-to-image CLIP similarity, and LPIPS metrics to measure image quality, semantic match to the input caption, and low-level feature match with the reference image respectively. 
For the symbolic$\to$RepTok position-controlled generation, in order to determine whether or not the generated image respects the input bounding box, we run the detection model on the output image and compute Intersection over Union between the requested, and actual bounding box. We do not require the detected object's category to match the requested ImageNet class. Finally, for RepTok$\to$SONAR captioning, we use corpus BLEU-4 as a measure of the match between the predicted and the reference caption.

Spatial evaluation excludes 1,358 images without valid detected source boxes. More experimental details, including the relevant generation seeds, metric implementations, and fixed-checkpoint bootstrap intervals are provided in Supplementary Sec.~A.7 and Supplementary Sec.~B.2.

\subsection{Compared Models}
\label{sec:imagenet-models}

\subsubsection{GLW}
\label{sec:imagenet-glw-setup}

We train one five-specialist GLW using the broadcast, translation, cycle, and contrastive objectives of \citet{devillers2025global,bertinjohannet2026attention}. Its specialist-specific MLP encoders and decoders map specialist latent representations to a 1,024-dimensional global workspace and back (Figure~\ref{fig:glw-architecture}); the complete model has 50.87M learned parameters, of which approximately 10M are used for each one-to-one translation. The same GLW checkpoint is used for every ImageNet translation and comparison against baselines (Supplementary Sec.~A.2).

\subsubsection{Dedicated Unidirectional Baselines}
\label{sec:imagenet-dedicated-setup}

We begin by asking whether learning several translations jointly incurs a performance cost. For classification, we know the DINOv2 representation performs near the state of the art. We ask whether a linear probe outperforms the shared-latent methods. To determine whether architecture, rather than multi-directional training objectives, has a role in our classification performance, we also train a DINOv2-to-class MLP with the same architecture as the GLW's pathway. Similarly, for the spatial-control route, we train a symbolic-to-RepTok MLP. The MLPs have essentially the same architecture and active parameter counts as their GLW counterparts, but are optimized for a single direction.

Text-to-Image and Image-to-Text being highly popular tasks, a route-matched MLP is not the only informative baseline for them. The RepTok paper shows how to train a dedicated text-conditioned prior for image generation \citep{gui2026reptok}. We replicate three versions of it on our ImageNet augmented dataset: a compact version matched to GLW's \emph{total} parameter count (50M), a full-size version (796M), and a version (850M) conditioned on BGE rather than OpenCLIP tokens to match the shared-latent systems' input. This triple baseline is motivated by the need to distinguish the full performance of diffusion transformers from their performance when matched in parameters, and lastly, when conditioning on a single sentence embedding (BGE) rather than a sequence of text-token embeddings (OpenCLIP). For captioning, we need a baseline mapping one specialist token to another. We reproduce only the first image-text stage of V-SONAR \citep{qiu2026unifiedvisionlanguage} on ImageNet, replacing its visual backbone with RepTok.

All unidirectional baselines are trained on frozen specialist representations, like the GLW. The only one to deviate from this is the V-SONAR first-stage training, which fine-tuned the backbone encoder. Architectures, training recipes, and differences in frozen versus fine-tuned backbones are specified in Supplementary Sec.~A.4. Table~\ref{tab:imagenet-resources} reports the corresponding parameter and inference-cost accounting of all unidirectional baselines.

\subsubsection{Shared-Latent Approaches: MUNI and FlowBind}
\label{sec:imagenet-shared-setup}

We adapt MUNI's encoders, decoders and shared prior \citep{yeo2026muni} to our five specialists (approximately 11M parameters per pathway vs.\ 10M for GLW). Given the shared latent, MUNI's original velocity decoder transforms noise into a target via multistep flow matching. Our single-step decoder predicts the target directly. We use the single-step decoder in the main comparison because it improved image generation and captioning on ImageNet, although the original decoder achieved higher classification accuracy.

When adapting FlowBind's bidirectional flows \citep{cha2026flowbind} to the same specialists, we found that training on one-hot class vectors yielded poor classification accuracy. We therefore dequantize the class distribution and apply an isometric log-ratio (ILR) transform \citep{egozcue2003isometric}. We also test a CatFlow-inspired categorical endpoint loss \citep{eijkelboom2024variational}. Supplementary Sec.~A.3 details both models' adaptations. Supplementary Table~8 (Sec.~B.1) compares MUNI's original decoder and FlowBind's endpoint variant with their respective main configurations.

FlowBind shares encoder and decoder parameters, so its flows use 19.5M parameters, roughly twice the MUNI or GLW encoder count. Table~\ref{tab:imagenet-resources} reports active pathway and total model parameter counts, inference costs and estimated training FLOPs, excluding frozen specialists.

Crucially, to make our comparison as fair as possible, all shared-latent methods use the same source representations and frozen target renderers, both in training and inference.

\begin{table*}[t]
\centering

{\small
\begin{tabular}{@{}llrrrr@{}}
\hline
Family & Model/route & Total (M) & Active (M) & Infer. (GF) & Train (EF, est.) \\
\hline
Shared & GLW & 50.87 & 9.97 & 0.0199 & 0.4554 \\
 & MUNI (endpoint) & 98.62 & 11.02 & 0.0220 & 0.0655 \\
 & FlowBind (ILR) & 80.04 & 19.42 & 0.3880 & 0.4894 \\
\hline
Dedicated & DINO$\to$class: linear & 0.77 & 0.77 & 0.0015 & 0.0000593--0.0000815$^{a}$ \\
 & DINO$\to$class: matched MLP & 10.21 & 10.21 & 0.0204 & 0.0002879--0.0004318$^{a}$ \\
 & Symbolic$\to$RepTok: matched MLP & 10.21 & 10.21 & 0.0204 & 0.003569 \\
 & OpenCLIP$\to$RepTok: 50M prior & 49.99 & 49.99 & 84.28 & $\geq$0.19927$^{b}$ \\
 & OpenCLIP$\to$RepTok: 796M prior & 796.39 & 796.39 & 1354.19 & 3.2008 \\
 & BGE$\to$RepTok: 850M prior & 850.13 & 850.13 & 624.28 & 1.4748 \\
 & RepTok$\to$SONAR: V-SONAR stage 1 & 92.10 & 5.51$^{c}$ & 0.0110$^{c}$ & 18.4001$^{c}$ \\
\hline
\end{tabular}
}
\caption{Learned parameters and computational costs for the ImageNet experiments. For the shared-latent models we report these numbers for BGE$\to$RepTok; numbers may vary slightly for MUNI and GLW which have different specialist sizes. Inference FLOPs exclude specialist feature extraction and backbone decoding. FLOPs are estimated from profiled function calls of training or inference.}
\label{tab:imagenet-resources}
{\small $^{a}$Range across three separately trained seeds, up to each selected checkpoint. $^{b}$Lower bound excluding frozen OpenCLIP conditioning. $^{c}$V-SONAR's active parameters and inference FLOPs count only the connector. Because V-SONAR fine-tunes its RepTok visual encoder, its training FLOPs also include the encoder's forward and backward passes.}
\end{table*}

\subsection{Results}
\label{sec:imagenet-results}

\subsubsection{Comparison with Unidirectional Baselines}
\label{sec:imagenet-results-dedicated}

\begin{table*}[t]
\centering

{\small

\begin{minipage}[t]{0.44\textwidth}

\begin{tabular*}{\linewidth}{@{\extracolsep{\fill}}lr@{}}
\multicolumn{2}{@{}l}{\textbf{(a) Image classification}} \\
\toprule
Model & Top-1 (\%) $\uparrow$ \\
\midrule
GLW & 81.70 \\
Linear probe & $\mathbf{83.65\pm0.05}$ \\
Matched MLP & $81.57\pm0.07$ \\
\bottomrule
\end{tabular*}

\par\medskip

\begin{tabular*}{\linewidth}{@{\extracolsep{\fill}}lr@{}}
\multicolumn{2}{@{}l}{\textbf{(b) Spatial control}} \\
\toprule
Model & IoU $\uparrow$ \\
\midrule
GLW & \textbf{0.4601} \\
Matched MLP & 0.4146 \\
\bottomrule
\end{tabular*}

\end{minipage}
\hfill
\begin{minipage}[t]{0.53\textwidth}

\begin{tabular*}{\linewidth}{@{\extracolsep{\fill}}lrrr@{}}
\multicolumn{4}{@{}l}{\textbf{(c) Text-to-image generation}} \\
\toprule
Model & FID $\downarrow$ & CLIP $\uparrow$ & LPIPS $\downarrow$ \\
\midrule
GLW & 4.33 & 0.3110 & 0.6506 \\
50M RepTok prior & 15.19 & 0.3120 & 0.6830 \\
796M RepTok prior & \textbf{2.99} & \textbf{0.3324} & \textbf{0.6375} \\
850M BGE prior & 3.04 & 0.3255 & 0.6579 \\
\bottomrule
\end{tabular*}

\par\medskip

\begin{tabular*}{\linewidth}{@{\extracolsep{\fill}}lr@{}}
\multicolumn{2}{@{}l}{\textbf{(d) Image captioning}} \\
\toprule
Model & BLEU-4 $\uparrow$ \\
\midrule
GLW & \textbf{11.218} \\
V-SONAR stage 1 & 11.150 \\
\bottomrule
\end{tabular*}

\end{minipage}
}

\caption{
GLW and dedicated predictors on the official ImageNet validation
set. The \emph{same GLW checkpoint} is used throughout.
Each subtable reports only task-relevant metrics;
the two classification baselines were independently trained
with three seeds (mean $\pm$ standard deviation where applicable).
The spatial GLW and matched MLP use 48,642 valid-box cases
and 50,000 image-derived box commands, respectively, so
their comparison is not perfectly cohort-matched.
Full architectural details appear in Supplementary Sec.~A.4.
The RepTok priors differ in conditioning and size:
the 50M and 796M models use OpenCLIP token conditioning;
the 850M model uses a projected BGE embedding.
Their numerical differences are not attributable solely
to parameter count.
}
\label{tab:imagenet-dedicated}

\end{table*}

\paragraph{Classification.} GLW achieves 81.70\% top-1 accuracy, close to the 81.57\% of the separately trained, pathway-matched MLP; the DINOv2 linear probe performs better (83.65\%). That the linear probe outperforms both GLW and the pathway-matched MLP suggests that the nonlinear translation pathway, rather than multidirectional training, explains their lower classification accuracy.

\paragraph{Spatial control.} GLW obtains higher IoU between the requested and detected bounding boxes than the dedicated symbolic-to-RepTok MLP (0.460 versus 0.415). The MLP therefore shows no advantage from being trained exclusively for this translation; conversely, the GLW appears to benefit from its joint training across additional modalities and specialists.

\paragraph{Text-to-image generation.} GLW achieves much better FID (4.33 versus 15.19) and lower LPIPS (0.651 versus 0.683) than the 50M RepTok prior matched to its total parameter count, although the prior has marginally higher CLIP similarity (0.3120 versus 0.3110). This shows that learning several translation directions need not compromise text-to-image generation compared with a dedicated diffusion transformer of the same size. The larger 796M prior, however, outperforms GLW on all three metrics; the 850M BGE-conditioned prior also has better FID and CLIP similarity, but slightly worse LPIPS. This seems to point in two directions: 1) conditioning on a single sentence (BGE) embedding appears to limit performance compared with the DiT's usual sequence of text-token embeddings (OpenCLIP), and 2) the original RepTok recipe performs better than GLW, mainly because of its 15-times higher parameter count.

\paragraph{Image captioning.} GLW reaches 11.218 corpus BLEU-4, compared with 11.150 for the first-stage RepTok--V-SONAR adaptation. The two systems therefore perform comparably on captioning, despite GLW being trained on all translation directions, and the baseline's backbone encoder being finetuned for the specific task (but frozen in GLW). For details, see Supplementary Sec.~A.4.\\

Having compared GLW with dedicated unidirectional models, we find that learning several translation directions together does not produce a consistent performance penalty relative to these baselines. GLW performs comparably to the matched classifier and the first-stage captioning baseline, and scores higher than the dedicated spatial-control MLP, while the DINOv2 linear probe and larger image-generation priors do better on some measures.

\subsubsection{Comparison Across Shared-Latent Architectures}\
\label{sec:imagenet-results-shared}

We now set out to ask: \textit{can GLW remain competitive with other shared-latent approaches, which also learn multiple translation directions within a single system?} We compare it with MUNI and FlowBind on the same five-specialist ImageNet benchmark.

\begin{table*}[t]
\centering

{\small
\begin{tabular}{@{}lrrrrrr@{}}
\hline
 & Class & \multicolumn{3}{c}{Text$\to$image} & Symbolic$\to$image & Image$\to$text \\
Model & Top-1 (\%) & FID $\downarrow$ & CLIP $\uparrow$ & LPIPS $\downarrow$ & IoU $\uparrow$ & BLEU-4 $\uparrow$ \\
\hline
GLW & \textbf{81.70} & \textbf{4.33} & \textbf{0.3110} & \textbf{0.6506} & \textbf{0.4601} & 11.218 \\
MUNI (endpoint) & 76.76 & 4.71 & 0.3080 & 0.6542 & 0.3575 & \textbf{11.478} \\
FlowBind (ILR) & 75.54 & 19.26 & 0.2883 & 0.6982 & 0.3323 & 5.698 \\
\hline
\end{tabular}
}
\caption{ImageNet one-to-one translations using one primary configuration per shared-latent architecture. Top-1, text-to-image generation, and captioning use 50,000 validation samples; box IoU results use the 48,642 valid-box subset. Higher is better for Top-1, CLIP, box IoU, and BLEU; lower is better for FID and LPIPS. See Supplementary Table~8 for MUNI (velocity) and FlowBind (+endpoint loss).}
\label{tab:imagenet-shared}
\end{table*}

GLW leads MUNI and FlowBind on all three text-to-image measures, classification (81.70\% vs.\ 76.76\% and 75.54\%) and commanded-box IoU (0.460 vs.\ 0.357 and 0.332) in Table~\ref{tab:imagenet-shared}. MUNI slightly exceeds GLW on caption BLEU (11.478 vs.\ 11.218), and both outperform FlowBind. These checkpoints show that GLW is competitive but cannot establish a general ranking. Our paired bootstrap intervals (Supplementary Sec.~B.2) quantify variability across evaluation images, not across independent training runs.

The performance differences in Table~\ref{tab:imagenet-shared} come with distinct computational costs (Table~\ref{tab:imagenet-resources}). Because all methods share the specialists, we exclude them from this analysis. For the representative BGE$\to$RepTok route, GLW uses an estimated 0.0199 GFLOPs per inference, 9.5\% fewer than MUNI (endpoint, 0.0220 GFLOPs) and 94.9\% fewer than FlowBind (0.3880 GFLOPs), which performs 10 Euler steps both forward and backward. Training up to the evaluated checkpoints requires an estimated 0.4554 EFLOPs for GLW, versus 0.0655 for MUNI and 0.4894 for FlowBind: GLW uses about 7 times MUNI's training FLOPs but 7\% fewer than FlowBind. Indeed, MUNI doesn't require as many training steps as FlowBind, and it has less encode-and-decode operations per batch than the GLW approach (because GLW computes multiple losses for each batch).

The matched examples (randomly chosen) in Figure~\ref{fig:imagenet-qual} show how these systems can differ on individual inputs. For the text-to-image example, GLW and MUNI render recognizable waterfalls, whereas FlowBind departs more visibly from the requested scene. For the image captioning example, for an image of a female, white mannequin and black necklace MUNI identifies the mannequin, GLW identifies the necklace. FlowBind mislabels it as a notebook but adds the word "feminine". We illustrate the spatial control route by feeding a class and a bounding-box that changes in position and size, and looking at the predicted images. In Figure~\ref{fig:imagenet-qual}, it seems as though FlowBind ignores the bounding-box information, MUNI only considers its size, and the GLW (though imperfectly) takes both size and position into account (see Supplementary Sec.~C.1. for additional examples).

We have now shown, on this large-scale, 3-modality, 5-specialist ImageNet dataset, that the GLW approach can scale and remain \textbf{competitive} with MUNI and FlowBind; that is, on our own benchmark. We now set out to find out: \textit{would GLW remain competitive on an independently established dataset, using larger models and only pairwise supervision?}

\section{Image-text-audio Experiment}
\label{sec:external-experiment}

\subsection{Reconstructed Independent Benchmark}
\label{sec:external-data}

To test whether the ImageNet findings extend beyond our own five-specialist construction, we evaluate GLW on the image-text-audio benchmark used by MUNI and FlowBind \citep{yeo2026muni,cha2026flowbind}. It combines image-text pairs from LAION-COCO and Flickr30k, text-audio pairs from AudioCaps, and image-audio pairs from VGGSound; crucially, unlike ours, theirs is a pairs-only dataset: training samples are only matched two modalities at a time, never three. Recovering this benchmark required reconstructing web-hosted datasets: some original media were no longer available, and the exact population could not be recovered; nonetheless, our reconstructed dataset is comparable in numbers to the original. The retained data include 242,000 LAION-COCO pairs, 31,014 Flickr30k pairs, 91,254 AudioCaps training clips, and 182,600 VGGSound training clips; evaluation follows the corresponding reconstructed COCO, AudioCaps, and VGGSound cohorts. A full breakdown of our acquisition procedure can be found in Supplementary Sec.~A.5.

\subsection{Model Setups}
\label{sec:external-models}

Because our reconstructed data do not contain exactly the same media as the published experiments, obtaining a proper comparison across GLW, FlowBind and MUNI requires that we rerun the MUNI and FlowBind training (in addition, at the time of writing, there is no publicly available MUNI checkpoint).

Accordingly, we retrain both baselines on our reconstructed dataset and evaluate all three systems on the same local reconstructed test set. We again use the same image, text, and audio specialist encoders and generation decoders for all three shared-latent systems. Frozen encoders are CLIP ViT-L/14 for images, EmbeddingGemma-300M for text, and CLAP with its audio adapter for audio; frozen decoders are Stable-UnCLIP for images, AudioLDM for audio, and the finetuned Gemma3-1B text decoder released by \citet{cha2026flowbind}. These are specified in Supplementary Sec.~A.5. For FlowBind, we follow the published bidirectional-flow training recipe. Our replicated FlowBind model's caption-generation scores differ quite a bit from the published results; attempts to resolve that discrepancy are reported in Supplementary Sec.~B.3.

For the primary MUNI comparison, we retain its product-of-experts architecture and published training schedule, but omit the low-rank adaptation (LoRA) of its text decoder and the additional loss on generated text tokens. This MUNI(frozen) model keeps the text decoder frozen, as in GLW and FlowBind, so the models are compared on learning translations between specialist representations rather than on additional training of a text generator. We also reproduced MUNI with the published LoRA and token-level loss to check how closely our implementation matches the reported results (see Supplementary Sec.~B.3).

Finally, to compare models with similar total trainable capacity, we scale GLW's specialist-to-workspace MLP maps to 310.90M trainable parameters, close to MUNI's 315.85M, versus 567.97M for FlowBind. This is by far the largest GLW translation model evaluated in the literature. The three models' active parameters, learned-core inference computations, and estimated training FLOPs up to their evaluated checkpoints are compared in Table~\ref{tab:external-resources}; optimizer schedules and checkpoint selection are detailed in Supplementary Sec.~A.6.
\begin{table*}[t]
\centering

{\small
\begin{tabular}{@{}lrrrr@{}}
\hline
Model / target & Total params. (M) & Active (M) & Infer. (GFLOPs) & Train (EFLOPs, est.) \\
\hline
GLW (any target) & 310.90 & 103.63 & 0.207 & 0.0728 \\
MUNI (frozen; $\to$text) & 315.85 & 102.69 & 0.1954 & 0.0606 \\
MUNI (frozen; $\to$image) & 315.85 & 99.20 & 6.9214 & 0.0606 \\
MUNI (frozen; $\to$audio) & 315.85 & 71.84 & 0.1435 & 0.0606 \\
FlowBind (any target) & 567.97 & 357.37 & 7.143 & 2.3926 \\
\hline
\end{tabular}
}
\caption{Learned parameter counts and FLOPs estimated from profiled inference and training steps, on the reconstructed image-text-audio benchmark, with training costs accumulated to the evaluated checkpoints. MUNI has different decoders for each modality. Inference excludes specialist encoders and media generators.}
\label{tab:external-resources}
\end{table*}

\subsection{Evaluation}
\label{sec:external-eval}

We evaluate six one-to-one translation directions: text$\leftrightarrow$image, text$\leftrightarrow$audio, and image$\leftrightarrow$audio (we do not test MUNI's unconditional generation or the combination of several inputs). For generated images and audio, we compare the distributions of generated and reference samples using FID and Fr\'echet Audio Distance (FAD), respectively. For generated captions, CIDEr measures agreement with reference captions. We also measure whether outputs match their conditioning inputs, using CLIP similarity for image--text pairs, CLAP similarity for text--audio pairs, and audio--image similarity (AIS) for image-audio pairs. Each direction is evaluated with two measures, on 30,000 COCO images, 975 AudioCaps clips, or 15,413 VGGSound clips, as appropriate. Further details on specialist representations, rendering, and dataset reconstruction appear in Supplementary Sec.~A.5--Supplementary Sec.~A.7.

\subsection{Results}
\label{sec:external-results}

\begin{table*}[t]
\centering

{\small
\begin{tabular}{@{}llrrr@{}}
\hline
Direction & Metric & GLW & MUNI (frozen) & FlowBind \\
\hline
Text$\to$image & FID $\downarrow$ & 16.760 & 16.707 & \textbf{14.784} \\
 & CLIP $\uparrow$ & 26.621 & \textbf{26.830} & 26.304 \\
Image$\to$text & CIDEr $\uparrow$ & \textbf{16.812} & 16.561 & 16.461 \\
 & CLIP $\uparrow$ & \textbf{26.848} & 26.305 & 26.552 \\
Text$\to$audio & FAD $\downarrow$ & \textbf{3.242} & 3.467 & 3.815 \\
 & CLAP $\uparrow$ & \textbf{32.121} & 31.381 & 27.744 \\
Audio$\to$text & CIDEr $\uparrow$ & \textbf{31.801} & 30.372 & 29.703 \\
 & CLAP $\uparrow$ & 34.725 & 34.518 & \textbf{35.594} \\
Image$\to$audio & FAD $\downarrow$ & 2.436 & 2.189 & \textbf{2.076} \\
 & AIS $\uparrow$ & \textbf{92.110} & 90.224 & 88.224 \\
Audio$\to$image & FID $\downarrow$ & 30.083 & \textbf{22.048} & 23.055 \\
 & AIS $\uparrow$ & 94.360 & \textbf{95.777} & 93.455 \\
\hline
\end{tabular}
}
\caption{One-to-one translation on the reconstructed image-text-audio benchmark. We train MUNI, FlowBind and GLW on the reconstructed dataset and the same backbones, and compare them on the reconstructed test data. Lower is better for FID and FAD; higher is better for CIDEr, CLIP, CLAP, and AIS. Best result per metric in bold.}
\label{tab:external-results}
\end{table*}

Figure~\ref{fig:external-qual} illustrates the six translation directions using the same input for GLW, MUNI, and FlowBind. Once again, samples are randomly picked. For image and audio output directions, we see that all three approaches can produce images and sounds corresponding fairly well to the input modality, although their outputs differ considerably, and the audio tends to miss aspects of the request (for instance, the woman in panel (c)). For image captioning, neither method is quite right: given a photograph of a sandwich, GLW mentions purple fries, MUNI chicken, and FlowBind silverware. For the recording of goat bleats, GLW and MUNI correctly identify a goat, whereas FlowBind describes a rooster. Very importantly, these are individual examples, and we cannot conclude from them how reliably each model performs across the dataset. We therefore evaluate all six directions quantitatively in Table~\ref{tab:external-results}.

GLW leads on both measures for image-to-text and text-to-audio, on audio-to-text CIDEr, and on image-to-audio AIS. FlowBind achieves the best text-to-image FID, audio-to-text CLAP, and image-to-audio FAD, while MUNI leads both audio-to-image measures and text-to-image CLIP. Counting the twelve individual metrics yields \textbf{six first-place results for GLW, three for MUNI, and three for FlowBind}; counting only directions on which one model leads \emph{both} metrics yields two for GLW, one for MUNI, and none for FlowBind, with the other three directions split across methods.

All in all, no method leads across all six directions. Training computation also differs. GLW requires an estimated 0.0728 EFLOPs to reach its evaluated checkpoint, 20\% more than MUNI (0.0606 EFLOPs); FlowBind requires 2.3926 EFLOPs, approximately 33 times GLW's cost. For image-target inference, GLW uses approximately 97.0\% fewer learned-core FLOPs than either competitor, which both have flow decoders, although MUNI uses fewer FLOPs for audio and marginally fewer for text (Table~\ref{tab:external-resources}).

Our aim in choosing this dataset was to challenge the GLW on a much larger model scale, a pairs-only dataset, and particularly, to evaluate against MUNI and FlowBind on the datasets they were originally designed for. In doing so, we have reinforced our findings from the ImageNet dataset: the GLW can scale up to large naturalistic datasets, and remains \textbf{competitive} with other shared-latent architectures.

\section{Discussion and Conclusion}
\label{sec:conclusion}

Global Latent Workspace (GLW) architectures are cognitive science-inspired multimodal representation and translation systems that have displayed various properties of cross-modal adaptation of capabilities, robustness to unseen settings, and parameter and FLOP efficiency. Yet, it remained unknown whether GLWs can also work on large-scale naturalistic datasets.

We began by asking whether learning many translation directions together comes at the expense of performance on each single direction. We found no consistent penalty compared to a series of unidirectional baselines, although much larger text-to-image DiT models and a classification probe on DINOv2, an already high-quality image backbone, retained an advantage.

We then evaluated a GLW against recent shared-latent architectures. On our five-specialist ImageNet benchmark, GLW achieved the best results in classification, text-to-image generation, and spatial control, while remaining close to MUNI in image captioning. On the reconstructed, independently established image-text-audio benchmark, we scaled GLW to 311M parameters and found it competitive across all six translation directions. Our conclusion is that indeed, GLWs can work at large scales.

\citet{devillers2025global} compared combinations of GLW training objectives in ablation studies on smaller datasets. At ImageNet scale, the individual contributions of these objectives and of random weighting during fusion remain unknown.

How does the GLW compare to the shared-latent alternatives in many-to-many settings? Can the GLW, like MUNI, perform unconditional co-generation ? How does the GLW compare with other shared-latent systems in extreme data-scarcity settings ? Can it benefit from unpaired data? How does its performance scale with the number of parameters? How does it perform when we change the dimension of its central workspace representation? How does it depend on the quality of the specialists for successful learning? Can we ``plug in'', as with FlowBind, a new specialist after initial training, without retraining the encoders and decoders of the other specialists ? None of these questions find an answer in our results; they remain to be addressed by future studies.

Finally, with an existing attention mechanism for fusing specialist representations in the GLW \citep{bertinjohannet2026attention}, a process inspired by the Global Workspace hypothesis of \textit{reverberation} \cite{mashour2020conscious} could be tested in this architecture: decoding or ``broadcasting'' a single-specialist input to all the specialists, and re-encoding their contributions with selective attention into the workspace, to produce a grounded multimodal representation. This could be performed iteratively, and optimized for translation or downstream tasks. For all these reasons, unlocking GLWs on large-scale datasets is a significant step forward.

\section*{Code Availability}
The code repository associated with this work is available at
\url{https://github.com/RolandBERTINJOHANNET/unlocking-glw-at-scale}.

\section*{Acknowledgments}
This work was supported by ANITI (ANR-19-P3IA-0004 and ANR-23-IACL-0002), the ANR COCOBOT project (ANR-21-FAI2-0005), R\'egion Occitanie through the ``D\'efi Cl\'e Robotique centr\'ee sur l'humain'', and the European Research Council (ERC) Advanced Grant GLoW (grant agreement No. 101096017). Views and opinions expressed are those of the authors and do not necessarily reflect those of the European Union or the European Research Council Executive Agency. Neither the European Union nor the granting authority can be held responsible for them.

\bibliography{aaai2027}

\end{bibunit}
\clearpage
\setcounter{secnumdepth}{2}
\renewcommand{\bibliography}[1]{\clearpage\putbib[#1]}
\begin{center}
{\Large\bfseries Supplementary Material for Unlocking Global Latent Workspaces at Scale for Naturalistic Multimodal Datasets\par}
\medskip
Roland Bertin-Johannet and Rufin VanRullen
\end{center}
\begin{bibunit}
\appendix

\section{Reproducibility and Experimental Protocols}
\label{sec:supp-protocols}

\subsection{ImageNet Annotation Construction and Evaluation}
\label{sec:supp-imagenet-data}

We generated captions for ImageNet 2012 images with Qwen3-VL-30B-A3B-Instruct-FP8. Each user message contained the image followed by the prompt:
\begin{quote}
\noindent Describe this image in exactly two sentences. Sentence 1: describe the main subject in the foreground, including color, shape, texture, and approximate position in the frame. Sentence 2: describe the background and scene context, including colors, lighting, other objects, and their relative positions. Be factual, visually grounded, and avoid speculation.

\medskip
\noindent Known class hint: \{WNID\} (\{ImageNet devkit words\}), ImageNet class id \{one-based ILSVRC2012\allowbreak\_ID\}. Use this class only as context; if the visible content conflicts, describe what is actually visible.
\end{quote}
Generation used temperature zero and a maximum of 96 new tokens.

The symbolic representation comprises a 1,000-dimensional one-hot ImageNet class vector and four normalized bounding-box coordinates. A frozen YOLO11n detector provides the highest-confidence detected box, regardless of its predicted class. Of the 1,281,167 ImageNet training images, 36,447 had no detection. These images retained their ImageNet class labels and were assigned box coordinates $[0,0,0,0]$; they participated in the symbolic training losses. On the official 50,000-image ImageNet validation set, 1,358 images lacked valid boxes. Spatial-control evaluation therefore uses 48,642 images, while classification, text-to-image generation, and image captioning use all 50,000.

YOLO11n and ImageNet use different class taxonomies, so the highest-confidence box can enclose an object other than the annotated ImageNet class. The object-centric composition of ImageNet images partly mitigates this limitation, and qualitative inspection generally showed boxes around the intended objects. This annotation procedure is shared by GLW, MUNI, and FlowBind in their ImageNet comparisons.

\subsection{Global Latent Workspace Implementation and Training}
\label{sec:supp-gw}

We follow the GLW broadcast training and fusion procedure of \citet{bertinjohannet2026attention}, building on \citet{devillers2025global}. The dimensions of the DINOv2, RepTok, BGE, SONAR, and symbolic representations are 768, 768, 768, 1,024, and 1,004, respectively. Each specialist has a learned encoder into a 1,024-dimensional workspace and a learned decoder back to its specialist representation. Each encoder and decoder consists of a width-1,024 input projection followed by ELU, three single-linear-layer residual blocks, and a linear output projection. Each residual block computes
\begin{equation}
 h' = h+sW\left[\operatorname{ELU}(h+a)+b\right]+c,
\end{equation}
where $a$, $b$, $c$, and $s$ are learned scalars. Following Fixup initialization \citep{zhang2019fixup}, residual-branch weights and biases are initialized to zero, $s$ is initialized to one, and the remaining linear layers use Kaiming initialization. The input projection and three residual transformations constitute the four hidden layers. Pretrained specialists remain frozen. The encoders contain 25.433M parameters and the decoders 25.432M parameters, for 50.866M trainable parameters in total.

For a nonempty set $I$ of observed specialist views, fusion is
\begin{align}
 z_I &= \tanh\!\left(\sum_{i\in I}\alpha_i E_i(x_i)\right),\\
 \alpha_i &= \frac{\exp(u_i/\tau)}{\sum_{j\in I}\exp(u_j/\tau)},
 \quad u_i\overset{\mathrm{iid}}{\sim}\mathcal U(0,1),\quad \tau=0.1.
 \label{eq:supp-fusion}
\end{align}
Weights are resampled for multi-input fusion during training. At inference, observed views are equally weighted; a single observed view receives weight one.

The translation, demi-cycle, full-cycle, and contrastive loss coefficients are $\lambda_{\mathrm{tr}}=2$, $\lambda_{\mathrm{dcy}}=1$, $\lambda_{\mathrm{cyc}}=0.1$, and $\lambda_{\mathrm{ctr}}=0.01$. For DINOv2, RepTok, BGE, and SONAR targets, the representation loss combines mean-squared error, cosine distance with coefficient 10, and minibatch-variance matching, drawing on the variance-regularization principle of VICReg \citep{bardes2022vicreg}. Symbolic targets use class cross-entropy and smooth-$L_1$ box loss. We train with Adam (learning rate $10^{-4}$, no learning-rate schedule), batch size 2,048, for 22,895 optimizer updates. Checkpoint selection uses an internal holdout from the ImageNet training set; ImageNet validation images are used only for final GLW evaluation. The same ImageNet-trained GLW checkpoint is used for all translation directions in this benchmark.

\subsection{ImageNet Adaptations of MUNI and FlowBind}
\label{sec:supp-imagenet-models}

\paragraph{MUNI.}
We adapt MUNI's product-of-experts posterior, stochastic encoders, and learned shared prior \citep{yeo2026muni} to the five ImageNet representations. We first evaluated MUNI's flow-based target decoders (\emph{MUNI (velocity)}). Because this formulation performed poorly on several ImageNet translation tasks, we also trained direct target-vector decoders (\emph{MUNI (endpoint)}), which we use for the primary comparison. Both variants use the GLW encoder--decoder topology for their specialist mappings, with approximately 11M active parameters per one-to-one route, compared with approximately 10M for GLW. Their complete trainable models contain 102.0M and 98.6M parameters, respectively, including the learned shared prior.

For MUNI (velocity), given a target specialist vector $y$, noise $\epsilon$, and inferred shared state $z$, the decoder learns a flow field with interpolant $x_t=(1-t)\epsilon+ty$ and target velocity $y-\epsilon$ \citep{lipman2023flowmatching}:
\begin{equation}
 v_\theta(t,x_t;z)\approx y-\epsilon.
\end{equation}
The target representation is obtained with 25 Euler integration steps. MUNI (endpoint) instead predicts $\widehat y=D_\theta(z)$ directly.

Both configurations use batch size 512 and select the EMA checkpoint with the lowest conditional validation objective, evaluated every 1,000 updates. We follow MUNI's released training configuration, which samples self-reconstruction ($\overline{\mathcal L}_{\mathrm{self}}$, i.e., demi-cycle) and cross-modal prediction ($\overline{\mathcal L}_{\mathrm{cross}}$, i.e., translation) pathways with relative weights of 1:2:
\begin{equation}
 \mathcal L_{\mathrm{cond}}=
 \frac{\overline{\mathcal L}_{\mathrm{self}}+
 2\overline{\mathcal L}_{\mathrm{cross}}}{3}.
 \label{eq:supp-muni-select}
\end{equation}
The selected checkpoints were at step 232,000 for MUNI (velocity) and step 564,000 for MUNI (endpoint). The selection data consisted of 4,096 images sampled without replacement from official ImageNet validation (seed 20261021), which therefore also occur in the reported 50,000-image evaluation. Following MUNI's conditional sampling procedure, evaluation draws one posterior sample per example, using random seed 42.

\paragraph{FlowBind.}
We adapted FlowBind \citep{cha2026flowbind} to the five specialist representations and evaluated two treatments of the categorical symbolic view: a Euclidean transform in the primary \emph{FlowBind-ILR} model and a supervised endpoint objective in \emph{FlowBind (+endpoint loss)}. Because each FlowBind velocity field serves as both an encoder and a decoder depending on integration direction, we sized the fields to give approximately 19.4M active parameters per source-to-target route, roughly twice the 10M for GLW and 11M for MUNI. DINOv2, RepTok, and BGE features are mapped from 768 to 1,024 dimensions with learned adapters, while SONAR already has 1,024 dimensions.

\emph{FlowBind-ILR} converts the categorical class representation into Euclidean coordinates so it can be trained using the original continuous flow-matching loss. We dequantize the one-hot class using a Dirichlet-based procedure, then apply the isometric log-ratio (ILR) transform \citep{egozcue2003isometric} to map the resulting positive composition from the simplex to $\mathbb R^{999}$. We concatenate the four normalized box coordinates and zero-pad the resulting 1,003-dimensional vector to 1,024 dimensions. Evaluation uses the fixed dequantization seed 20261021. The training objective follows \citet{cha2026flowbind}, including the velocity regression and the endpoint term at $t=0$. For its time sampling, $t\sim\mathcal U(0,1)$ with probability 0.7 and $t=1$ with probability 0.3; the objective coefficients are one.

\emph{FlowBind (+endpoint loss)} instead zero-pads the original 1,004-dimensional class-and-box vector to 1,024 dimensions, retaining the one-hot categorical coordinates. To supervise those coordinates, we use categorical endpoint prediction related to CatFlow's categorical flow-matching formulation \citep{eijkelboom2024variational}. For $t<1$, the velocity prediction $v_{\mathrm{sym}}(t,x_t)$ gives the endpoint estimate
\begin{equation}
 \widehat y_t=x_t+(1-t)v_{\mathrm{sym}}(t,x_t),
\end{equation}
which is trained with class cross-entropy and mean box smooth-$L_1$ loss:
\begin{equation}
 \ell_{\mathrm{sym}}(\widehat y_t,y)=
 \lambda_{\mathrm{CE}}\operatorname{CE}(\widehat c_t,c)
 +\lambda_{\mathrm{box}}\operatorname{SmoothL1}(\widehat b_t,b).
 \label{eq:supp-flowbind-symbolic}
\end{equation}
At $t=1$, the endpoint estimate is $\widehat y_1=x_1$ independently of the predicted velocity, so its endpoint loss provides no gradient to the velocity field. We therefore replace that path loss with MSE on the full 1,024-dimensional velocity. A separate symbolic endpoint loss $\ell_{\mathrm{sym}}(z+v_{\mathrm{sym}}(0,z),y)$ is applied at $t=0$. The class and box coefficients were calibrated during training; at the evaluated checkpoint, $\lambda_{\mathrm{CE}}=0.3224$ and $\lambda_{\mathrm{box}}=23.8441$. The four continuous specialist views retain the standard FlowBind objective.

The \emph{FlowBind-ILR} model was trained for 1,325,000 updates with batch size 512, and FlowBind (+endpoint loss) for 677,000 updates with batch size 256. Conditional inference uses 10 backward Euler steps through the source flow and 10 forward Euler steps through the target flow.

\subsection{Unidirectional Baselines: Architectures and Training}
\label{sec:supp-dedicated-models}

The architecture-matched MLPs use the encoder and decoder topology of the
corresponding active GLW translation pathway: a specialist-to-workspace
encoder, a $\tanh$ activation, and a workspace-to-target decoder.

\paragraph{Image classification.}
We train a linear probe from the 768-dimensional DINOv2 representation to
1,000 ImageNet class logits, and an architecture-matched MLP with a
DINOv2-to-workspace encoder and a workspace-to-symbolic decoder. Both use
cross-entropy. Each baseline is trained with three seeds using AdamW, cosine
learning-rate decay, and early stopping. Learning rates and checkpoints are
selected using a stratified 5\% holdout from the ImageNet training set. The
selected epochs are 16, 21, and 22 for the linear probe and 4, 6, and 6 for
the matched MLP. On all 50,000 official ImageNet validation images, the linear
probe obtains $83.649\pm0.054\%$ top-1 accuracy and the matched MLP obtains
$81.569\pm0.073\%$ (mean $\pm$ standard deviation across training seeds).

\paragraph{Spatially controlled image generation.}
The symbolic-to-RepTok architecture-matched MLP takes the 1,004-dimensional
class-and-box representation as input and predicts the paired image's RepTok
representation, using a latent-space regression loss. It is trained for
50 epochs. For the natural-bboxes evaluation, each official ImageNet validation
image supplies its class and image-derived bounding-box command. We apply
YOLO11n to the generated images and compute IoU between the commanded box
and the highest-confidence detected box, assigning zero when no detection is
returned. Detection rates are reported in
Table~\ref{tab:supp-spatial-detection}; since the detection model and the 
classifier do not have the same class taxonomies, detection rate only indicates
the rate of detections, and says nothing about the correctness of the class.

\paragraph{Text-to-image generation.}
We train three variants of the RepTok latent Transformer prior
\citep{gui2026reptok} on the ImageNet-derived image--caption pairs. The
796M-parameter prior uses the published OpenCLIP ViT-B/32 text-token
conditioning; the 50.0M-parameter prior uses the same conditioning and matches
the total size of the 50.9M-parameter GLW, giving it approximately five times
the parameters of the active GLW BGE-to-RepTok pathway. The 850M-parameter
variant conditions on a single BGE sentence embedding projected into a token
sequence by a learned MLP.

Following the RepTok prior training recipe \citep{gui2026reptok}, we use
linear-interpolant flow matching with target $x-\epsilon$, AdamW (learning
rate $10^{-4}$, weight decay $10^{-4}$), 2,000 warmup steps followed by cosine
decay, batch size 256, bfloat16 precision, and conditioning dropout probability
0.1. Each prior is trained for 200,000 optimizer updates. Inference uses 40
flow-integration steps and classifier-free guidance of 3.5 for
$t\in[0.3,0.9]$, requiring 65 prior-network evaluations. Counting the learned
translation modules, the 50M prior requires approximately 4,230 times the
inference FLOPs of the GLW BGE-to-RepTok pathway, excluding the common frozen
image-rendering cost.

\paragraph{Image captioning.}
We adapt the first image--text training stage of V-SONAR
\citep{qiu2026unifiedvisionlanguage}, replacing its visual backbone with a
RepTok image encoder. Following that stage's training procedure, an attention
connector predicts the frozen SONAR text embedding using mean-squared error
on paired images and captions. The RepTok encoder is frozen for the first
2,000 updates and subsequently fine-tuned with the connector, for 274,000
updates in total (batch size 512). The first-stage V-SONAR adaptation trains
92.1M parameters, including the visual encoder and connector. Predicted
1,024-dimensional SONAR embeddings are decoded with the frozen English SONAR
decoder (maximum 256 tokens); captions are scored by corpus BLEU-4 using
sacreBLEU.

\begin{table}[t]
\centering
\setlength{\tabcolsep}{3pt}
{\small
\begin{tabular}{@{}lr@{}}
\hline
Model & Detection rate (\%) \\
\hline
\multicolumn{2}{@{}l}{\emph{Natural bboxes: shared-latent models ($n=48{,}642$)}} \\
GLW & 98.87 (98.77--98.96) \\
MUNI (endpoint) & 98.71 (98.61--98.81) \\
MUNI (velocity) & 98.68 (98.58--98.79) \\
FlowBind & 98.60 (98.50--98.71) \\
FlowBind (+endpoint loss) & 98.47 (98.37--98.58) \\
\hline
\multicolumn{2}{@{}l}{\emph{Natural bboxes: unidirectional baseline ($n=50{,}000$)}} \\
Architecture-matched MLP & 97.88 (97.75--98.01) \\
\hline
\end{tabular}
}
\caption{YOLO11n detection rates for spatial-control generations on the
official ImageNet validation set. Detection rate is the percentage of
generated images with at least one detected object, regardless of its
predicted category Parentheses give 95\% bootstrap intervals.
The shared-latent models are evaluated on 48,642 images with usable natural
bounding boxes; the unidirectional matched MLP is reported on 50,000 images.}
\label{tab:supp-spatial-detection}
\end{table}

\subsection{Reconstruction of the Image--Text--Audio Dataset}
\label{sec:supp-external-data}

We followed MUNI's data-acquisition procedure \citep{yeo2026muni} to
reconstruct the image--text--audio benchmark. Some web-hosted media had become
unavailable; Table~\ref{tab:supp-reconstruction} gives the retained sample
counts.

\begin{table}[htbp]
\centering
\setlength{\tabcolsep}{4pt}
{\small
\begin{tabular}{@{}lrr@{}}
\hline
Dataset & MUNI & Ours \\
\hline
LAION--COCO (train) & 242,000 & 242,000 \\
Flickr30k (train) & $\sim$30,000 & 31,014 \\
AudioCaps v2 (train) & 91,254 & 91,254 \\
VGGSound (train)$^{a}$ & 183,729 & 182,600 \\
\hline
COCO 2014 (eval.) & 30,000 & 30,000 \\
AudioCaps (eval.) & 975 & 975 \\
VGGSound (eval.)$^{b}$ & 15,446 & 15,413 \\
\hline
\end{tabular}
\par
{\small $^{a}$1,129 clips unavailable. $^{b}$33 clips unavailable.}
}
\caption{Dataset reconstruction relative to MUNI's reported populations.
Training counts denote paired records; evaluation counts denote images
(COCO) or clips (AudioCaps and VGGSound).}
\label{tab:supp-reconstruction}
\end{table}

\paragraph{Image--text data.}
For LAION--COCO, we applied MUNI's selection criteria to obtain 242,000
eligible image--caption pairs, replacing web-hosted images that could no
longer be retrieved. For Flickr30k, we used all 31,014 entries in the
available distribution. MUNI reports approximately 30,000 Flickr30k
training pairs; the precise subset underlying that count remains unexplained
by the published dataset specification.

\paragraph{Audio data.}
We retained the AudioCaps v2 identities used by MUNI: 91,254 training clips
and 975 evaluation clips. We excluded 1,129 unavailable VGGSound training
clips and 33 unavailable evaluation clips. The COCO evaluation uses the same
30,000 image identities and caption references as MUNI.

\paragraph{Specialist representations.}
We extract 768-dimensional representations using EmbeddingGemma-300M for
text, CLIP ViT-L/14 for images, and CLAP with the audio adapter for audio.
Feature normalization follows MUNI's image--text--audio preprocessing
procedure. For generation, the common frozen specialist decoders are the
FlowBind-released Gemma3-1B text decoder (fine-tuned before FlowBind training),
Stable-UnCLIP for images, and AudioLDM for audio
\citep{cha2026flowbind}. The text decoder is conditioned using the released
FlowBind projection weights; the same frozen decoder is used by GLW,
FlowBind, and the feature-only MUNI comparison. The separate MUNI reproduction
with text-decoder adaptation is reported in Section~\ref{sec:supp-external-extended}.

\subsection{Image--Text--Audio Training Protocols}
\label{sec:supp-external-models}

\paragraph{GLW.}
For checkpoint selection, we reserved 4,096 pairs from each of the image--text, text--audio, and image--audio training groups before optimization.

All three specialist representations and the shared workspace are 768-dimensional. Each specialist has an independent encoder and decoder. Each interface uses width 2,812, with a $768\to2{,}812$ input projection, three two-linear-layer residual blocks, and a $2{,}812\to768$ output projection. The residual blocks compute
\begin{align}
 u &= W_1\operatorname{SiLU}(\operatorname{LN}(h)),\\
 h' &= h+W_2\operatorname{Dropout}_{0.1}
 \left[\operatorname{SiLU}(\operatorname{LN}(u))\right],
\end{align}
where $\operatorname{LN}$ denotes layer normalization and $W_2$ is initialized to zero. Each encoder or decoder interface contains approximately 51.817M parameters; the three encoders together contain 155.452M parameters, as do the three decoders, for 310.905M trainable parameters in total. Encoded specialist representations are fused by weighted averaging followed by $\tanh$.

Optimization used AdamW (learning rate $10^{-4}$), a global pair batch of 1,024, and bfloat16 mixed precision. A two-epoch linear warmup was followed by a multiplicative learning-rate reduction of 0.94 every five epochs. Exponential-moving-average (EMA) weights were updated with decay 0.9995. The selected EMA checkpoint was at 10,420 optimizer updates (20 epochs), corresponding to an estimated 0.072772 EFLOPs of learned-core training.

\paragraph{MUNI and FlowBind.}
Both MUNI configurations were trained for 200 epochs (107,133 optimizer
updates on our reconstructed data) with batch size 1,024, following the
published epoch budget \citep{yeo2026muni}. FlowBind was trained using the
published Adam optimization procedure (learning rate $10^{-4}$, global batch
size 1,024) for 535,535 updates \citep{cha2026flowbind}.

\subsection{Evaluation Details and Uncertainty Estimation}
\label{sec:supp-metrics}

ImageNet RepTok representations were rendered with 50 sampling steps and
per-image random seed $21001+k$ ($k=0$ for the first official-validation
image). LPIPS used an AlexNet backbone; text--image similarity used OpenCLIP
ViT-B/32. Caption BLEU-4 was computed at the corpus level.

We computed 95\% percentile confidence intervals from 10,000 paired bootstrap
resamples of ImageNet examples (seed 0), applying the same resampled indices
to both models and recomputing corpus-level metrics. These intervals reflect
variation over test examples for fixed checkpoints and generation draws, not
training seeds. Classification baseline standard deviations instead summarize
three independent training seeds. FID is a point estimate because the
per-example feature statistics needed for its bootstrap were not retained.

\subsection{Computational Cost Estimation}
\label{sec:supp-compute}

We profile the executed operations of the learned translation modules to
estimate inference and training FLOPs. Training estimates accumulate the
profiled forward and backward operations over the executed batch sizes and
optimizer updates up to each evaluated checkpoint. Inference counts all
learned-core evaluations used by the corresponding sampling procedure,
including repeated flow or diffusion-prior evaluations. Frozen specialist
feature extraction and final media generation are excluded from learned-core
inference costs. These FLOP estimates are not hardware-utilization
measurements.

For the ImageNet classification baselines, early stopping selected epochs
16/21/22 (linear probe) and 4/6/6 (matched MLP), respectively. Their training
FLOPs are accumulated to those selected checkpoints. RepTok-prior inference
counts 65 prior-network evaluations per sample: 25 classifier-free-guidance
pairs and 15 single evaluations. The compact prior's training cost excludes
frozen text conditioning and is therefore a lower bound.

The first-stage V-SONAR adaptation fine-tunes its RepTok visual encoder after
the initial frozen-encoder period. Its 92.10M total trainable parameters include
that visual encoder, but the 5.51M active parameters and 0.011016 GFLOPs of
learned-path inference count only the connector, excluding RepTok encoding
and SONAR generation. Its 18.400087 EFLOPs of training include the connector
operations from profiling plus an analytical estimate for the RepTok encoder's
forward and backward passes during fine-tuning. The RepTok encoder itself
was not profiled.

On the image--text--audio benchmark, frozen-specialist MUNI requires
0.060613 EFLOPs of learned-core training to its evaluated checkpoint, without
LoRA or the additional token-level loss. Its text-output pathway costs
0.195428 GFLOPs up to the predicted text feature, or 0.205160 GFLOPs when
including the learned feature-to-three-token-prefix projection required to
condition the frozen text decoder. Frozen Gemma3-1B autoregressive generation
is excluded from both figures. The separately reproduced MUNI-LoRA experiment
also incurs Gemma3-1B forward and activation-backward computation during
training, which is estimated analytically, with gradients for the trainable
LoRA weights but not frozen Gemma weights.

\section{Additional Results}
\label{sec:supp-results}

\subsection{Alternative MUNI and FlowBind Formulations on ImageNet}
\label{sec:supp-variants}

We quantify the effects of the alternative MUNI decoder and FlowBind symbolic loss introduced in Section~\ref{sec:supp-imagenet-models}, in Table~\ref{tab:supp-imagenet-variants}.

\begin{table*}[t]
\centering
\setlength{\tabcolsep}{5pt}
{\small
\begin{tabular}{@{}lrrrr@{}}
\hline
 & \multicolumn{2}{c}{MUNI (velocity)} & \multicolumn{2}{c}{FlowBind (+endpoint loss)} \\
Metric & Value & $\Delta$ & Value & $\Delta$ \\
\hline
Top-1 (\%) $\uparrow$ & 78.72 & +1.96 & 77.02 & +1.47 \\
FID $\downarrow$ & 23.58 & +18.86 & 13.45 & -5.81 \\
CLIP $\uparrow$ & 0.2861 & -0.0219 & 0.2945 & +0.0062 \\
LPIPS $\downarrow$ & 0.6985 & +0.0443 & 0.6830 & -0.0152 \\
Box IoU $\uparrow$ & 0.3142 & -0.0432 & 0.3971 & +0.0648 \\
Detection (\%) $\uparrow$ & 98.68 & -0.03 & 98.47 & -0.13 \\
BLEU-4 $\uparrow$ & 6.404 & -5.073 & 5.700 & +0.002 \\
\hline
\end{tabular}
}
\caption{Additional ImageNet formulations. Deltas are alternative minus primary within each architecture: MUNI (velocity) minus MUNI (endpoint), and FlowBind (+endpoint loss) minus \textit{FlowBind-ILR}.}
\label{tab:supp-imagenet-variants}
\end{table*}

MUNI's original velocity-decoder formulation does not transfer well to this
ImageNet setting: its classification accuracy is higher, but image generation
and captioning deteriorate substantially relative to the endpoint variant.
FlowBind's alternative endpoint-loss formulation is marginally stronger overall
than the ILR formulation, with better FID and box IoU despite a slightly lower
detection rate.
The primary MUNI (endpoint) and FlowBind-ILR models required 0.065509 and
0.489412 EFLOPs of learned-core training, respectively, through their
evaluated checkpoints.

\subsection{Paired Model Differences on ImageNet}
\label{sec:supp-imagenet-extended}

Paired score differences relative to GLW and their 95\% bootstrap confidence intervals are reported in Table~\ref{tab:supp-paired}.

\begin{table*}[t]
\centering
\setlength{\tabcolsep}{5pt}
{\small
\begin{tabular}{@{}lrr@{}}
\hline
Metric & MUNI (endpoint) $-$ GLW & FlowBind $-$ GLW \\
\hline
Top-1 (pp) & $-4.936\;[-5.254,-4.622]$ & $-6.154\;[-6.480,-5.844]$ \\
CLIP & $-0.00304\;[-0.00323,-0.00285]$ & $-0.02268\;[-0.02294,-0.02242]$ \\
LPIPS & $+0.00361\;[+0.00327,+0.00396]$ & $+0.04767\;[+0.04715,+0.04819]$ \\
Box IoU & $-0.10261\;[-0.10490,-0.10025]$ & $-0.12780\;[-0.13020,-0.12539]$ \\
Detection (pp) & $-0.156\;[-0.282,-0.029]$ & $-0.263\;[-0.395,-0.132]$ \\
BLEU-4 & $+0.260\;[+0.210,+0.310]$ & $-5.520\;[-5.578,-5.462]$ \\
\hline
\end{tabular}
}
\caption{Difference from GLW on ImageNet, with 95\% paired-example bootstrap intervals. Accuracy and detection differences are percentage points. Higher is better for accuracy, CLIP, IoU, detection, and BLEU; lower is better for LPIPS.}
\label{tab:supp-paired}
\end{table*}

The intervals show a consistent GLW advantage in class prediction, generated-image similarity, and spatial control for these fixed checkpoints. MUNI (endpoint) instead has a positive caption BLEU-4 difference of 0.260 [0.210, 0.310]. FID is excluded because a paired confidence interval was unavailable.

\subsection{Reproduction Analyses on the Image--Text--Audio Benchmark}
\label{sec:supp-external-extended}

\paragraph{Comparison with published results.}
Because we reconstructed the original training datasets and cannot exclude
other differences between our implementations and those of the published
MUNI and FlowBind experiments, we compared our local reproductions with
the published reference scores in Table~\ref{tab:supp-published-reference}.
For MUNI, we also reproduced its published text-decoder LoRA adaptation and
token-level training objective \citep{yeo2026muni}, separately from the
feature-only configuration used in the main comparison. Together, these
changes increased image-to-text CIDEr from 16.56 to 55.55 and audio-to-text
CIDEr from 30.37 to 46.03.
The adapted MUNI reproduction adds the token-level objective and LoRA
training, requiring forward and activation-backward computation through the
frozen Gemma weights as well as gradients for the trainable LoRA modules.
The primary feature-only MUNI comparison does not use this objective.

\begin{table*}[t]
\centering
\setlength{\tabcolsep}{3pt}
{\small
\begin{tabular}{@{}llrrrrr@{}}
\hline
Direction & Metric & MUNI frozen & MUNI adapted & MUNI pub. & FlowBind 200K & FlowBind pub. \\
\hline
Text$\to$image & FID $\downarrow$ & -- & 16.45 & 14.73 & 14.88 & 20.13 \\
Image$\to$text & CIDEr $\uparrow$ & 16.56 & 55.55 & 57.72 & 16.52 & 42.57 \\
 & CLIP $\uparrow$ & 26.30 & 29.34 & -- & -- & -- \\
Text$\to$audio & FAD $\downarrow$ & -- & 3.39 & 3.52 & 3.59 & 4.64 \\
Audio$\to$text & CIDEr $\uparrow$ & 30.37 & 46.03 & 43.72 & 28.63 & 54.41 \\
 & CLAP $\uparrow$ & 34.52 & 39.25 & -- & -- & -- \\
Image$\to$audio & FAD $\downarrow$ & -- & 2.22 & 1.98 & 2.23 & 2.12 \\
Audio$\to$image & FID $\downarrow$ & -- & 22.07 & 22.61 & 24.07 & 28.47 \\
\hline
\end{tabular}
}
\caption{Reproduction checks on the reconstructed benchmark. ``MUNI frozen''
uses feature-level training; ``MUNI adapted'' reproduces the published
text-decoder adaptation and token-level objective. ``FlowBind 200K'' is an
additional run matched to the published optimization budget. Published fidelity scores are from
\citet{yeo2026muni}, Table~8. Arrows indicate metric direction; a dash
means the quantity is not reported here.}
\label{tab:supp-published-reference}
\end{table*}

The adapted MUNI reproduction is close to the published results overall.
The FlowBind reproduction shows a much larger discrepancy specifically for
text outputs: image-to-text and audio-to-text CIDEr are much lower than the
published values, although the image and audio fidelity scores are comparable
or better.

To test whether this discrepancy reflected our longer primary FlowBind
training budget, we also trained FlowBind for 200,090 updates, close to the
200,000 updates reported in the original paper. This did not materially
improve the text-output results: image-to-text CIDEr was 16.52 rather than
16.46, and audio-to-text CIDEr was 28.63 rather than 29.70. The primary 535,535-update model required 2.392577 EFLOPs of learned-core
training through its evaluated checkpoint.

To our knowledge, we followed FlowBind's published optimization procedure
and used its released, previously fine-tuned Gemma3-1B text decoder, which
remains frozen during multimodal training \citep{cha2026flowbind}. Nevertheless,
our local FlowBind results are substantially below the published text-output
scores. The limited effect of the shorter training run, together with the
closer agreement for non-text fidelity metrics, suggests that the discrepancy
is unlikely to be explained solely by the training duration or the changes
in dataset membership; its precise cause remains unresolved.

\section{Additional Qualitative Examples}
\label{sec:supp-qualitative}

\subsection{Additional ImageNet Qualitative Examples}
\label{sec:supp-imagenet-qual}

\begin{figure*}[t]
\centering
\includegraphics[width=\textwidth]{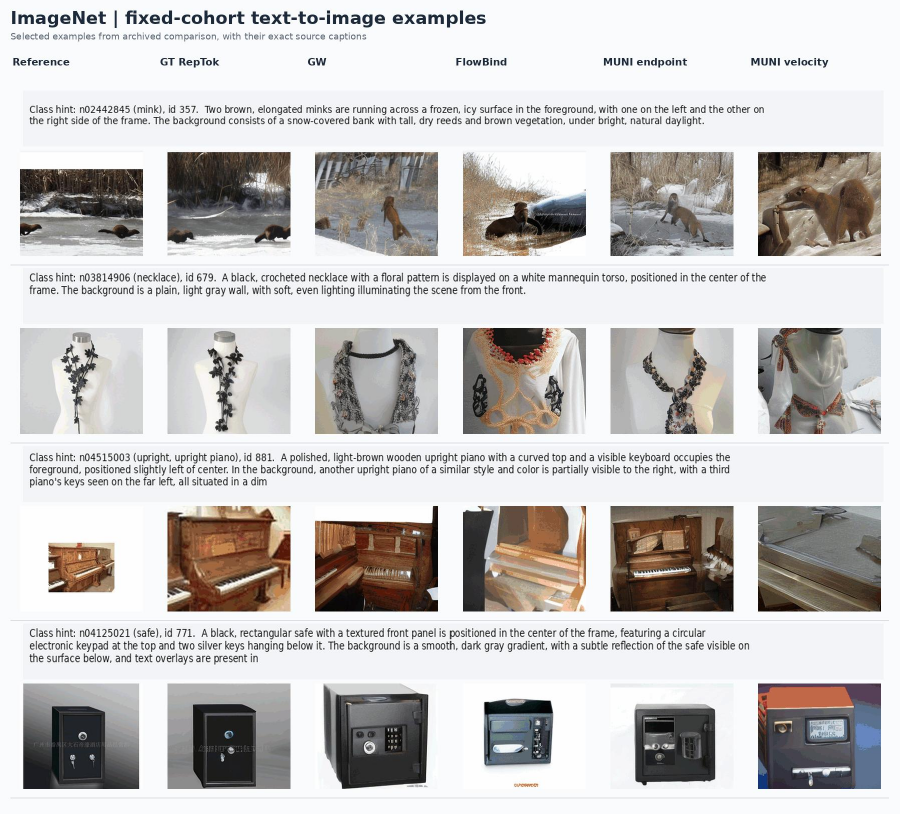}
\caption{Additional ImageNet text-to-image examples under matched source captions: (a) minks running across snow and ice, (b) a crocheted floral necklace, (c) an upright piano, and (d) an electronic safe. The leftmost column contains excerpts of the conditioning captions; generations use the complete captions. The compared methods are GLW, MUNI (endpoint), MUNI (velocity), and FlowBind. Examples come from the fixed qualitative gallery.}
\label{fig:supp-b1}
\end{figure*}

\begin{figure*}[t]
\centering
\includegraphics[width=\textwidth]{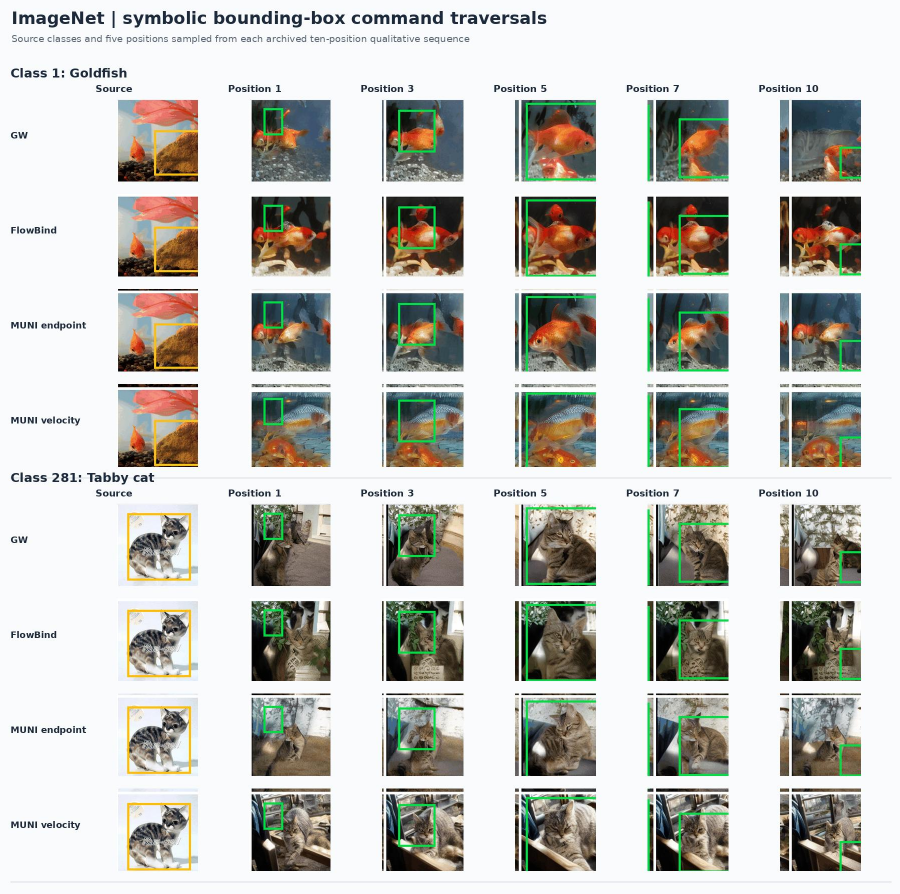}
\caption{Symbolic-to-image position control for goldfish and tabby cat. For each method, the left column shows the source image and its detected box; subsequent columns show generated images under commands at positions 1, 5, and 10 of a ten-position traversal. Green rectangles mark commanded boxes and orange rectangles mark source boxes. Each method receives the same class and box commands.}
\label{fig:supp-b2}
\end{figure*}

\begin{figure*}[t]
\centering
\includegraphics[width=\textwidth]{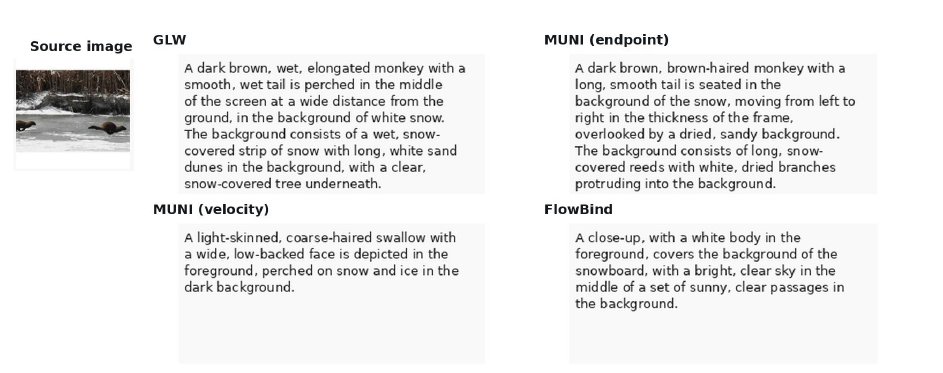}
\caption{ImageNet RepTok-to-SONAR caption generation. The left panel shows the conditioning image; the remaining panels reproduce the decoded captions from GLW, MUNI (endpoint), MUNI (velocity), and FlowBind for that image.}
\label{fig:supp-b3}
\end{figure*}

Figures~\ref{fig:supp-b1}--\ref{fig:supp-b3} provide additional matched
text-to-image generations, spatial-control traversals, and decoded captions.

\subsection{Additional Image--Text--Audio Qualitative Examples}
\label{sec:supp-external-qual}

\begin{figure*}[t]
\centering
\includegraphics[width=0.92\textwidth]{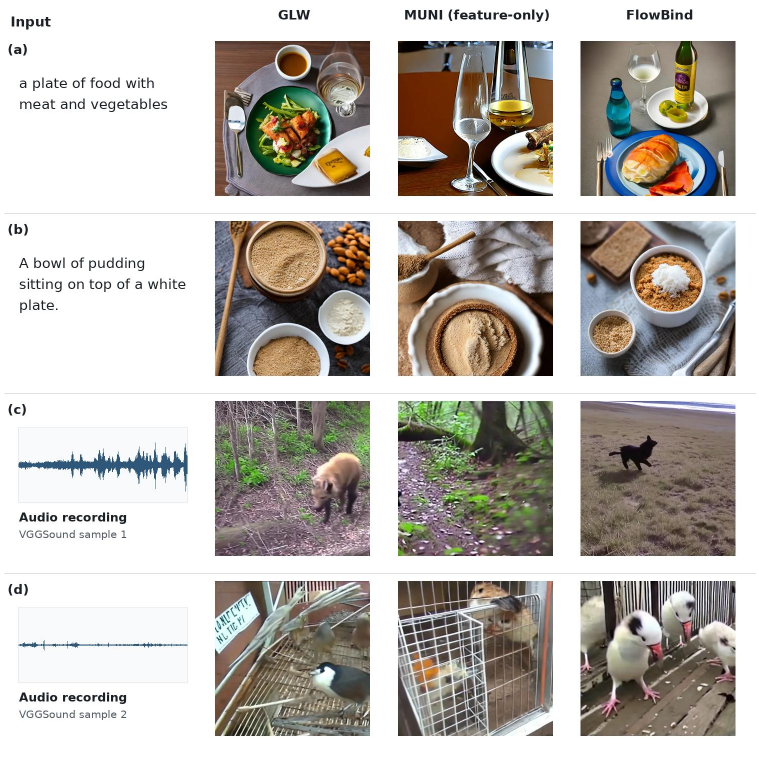}
\caption{Text-to-image (top two rows) and audio-to-image (bottom two rows) on the reconstructed benchmark. Each row begins with the conditioning input and shows generated outputs from GLW, feature-only MUNI, and FlowBind. Text inputs are COCO captions for a plate of food and a bowl of pudding; audio inputs are waveforms of two VGGSound recordings. Audio waveforms display the conditioning signals rather than generated sound. The text examples are the first two from the fixed qualitative subset; the audio examples are the first and third.}
\label{fig:supp-b4}
\end{figure*}

\begin{figure*}[t]
\centering
\includegraphics[width=0.92\textwidth]{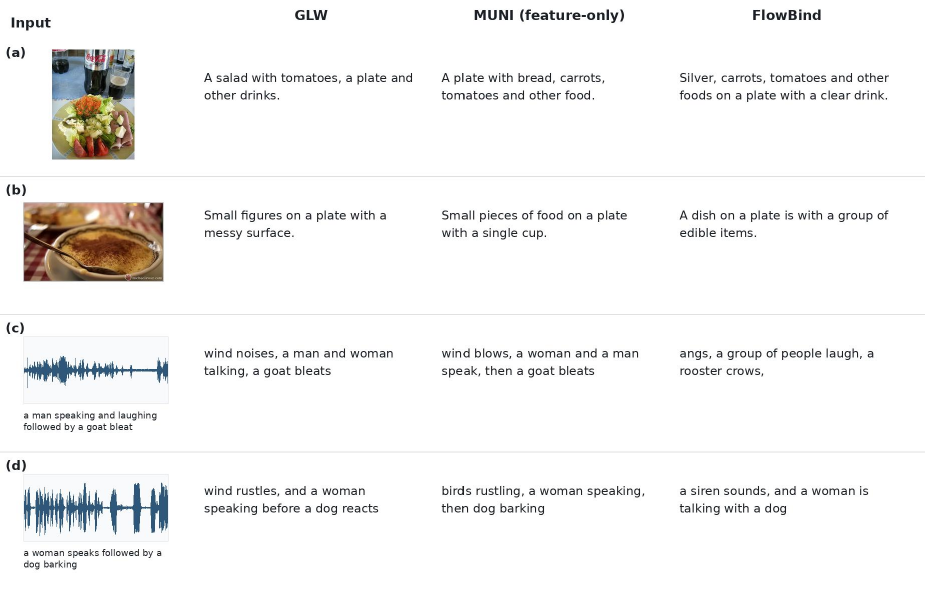}
\caption{Image-to-text (top two rows) and audio-to-text (bottom two rows) on the reconstructed benchmark. Each row shows the original COCO image or AudioCaps waveform followed by verbatim decoded predictions from GLW, feature-only MUNI, and FlowBind. Audio descriptions under the waveforms are human reference captions. Each direction uses the first two cases of its fixed, randomly selected qualitative subset.}
\label{fig:supp-b5}
\end{figure*}

Figures~\ref{fig:supp-b4} and~\ref{fig:supp-b5} show matched image and text outputs on the reconstructed image--text--audio benchmark.

\bibliography{aaai2027}

\end{bibunit}
\end{document}